\pdfoutput=1
\RequirePackage{fix-cm}
\documentclass[10pt,twocolumn,letterpaper]{article}
\usepackage{times,xspace,graphicx,amsmath,amssymb,booktabs}
\usepackage[dvipsnames]{xcolor}
\usepackage[numbers,sort&compress]{natbib}
\usepackage[format=plain,labelformat=simple,labelsep=period,font=small,compatibility=false]{caption}
\usepackage[font=footnotesize,skip=3pt,subrefformat=parens]{subcaption}
\usepackage[hyphens]{url}
\usepackage[shortlabels,inline]{enumitem}
\setlist[itemize]{noitemsep,leftmargin=*,topsep=0em}
\setlist[enumerate]{noitemsep,leftmargin=*,topsep=0em}
\usepackage{cuted} %< for strip environment
\usepackage{tikz}
\usetikzlibrary{positioning,arrows.meta,shapes.geometric,fit,backgrounds,calc}
\usepackage{pifont}
\usepackage{currfile} %< for \currfilebase macro
\usepackage{caption} %< for "\captionof" commands (teaser)
\usepackage{microtype}

\usepackage{float}
\AtBeginDocument{%
  \setlength{\abovedisplayskip}{7pt plus 1pt minus 1pt}%
  \setlength{\belowdisplayskip}{7pt plus 1pt minus 1pt}%
  \setlength{\abovedisplayshortskip}{7pt plus 1pt minus 1pt}%
  \setlength{\belowdisplayshortskip}{7pt plus 1pt minus 1pt}%
}

\definecolor{linkblue}{rgb}{0.21,0.49,0.74}
\usepackage[pagebackref,breaklinks,colorlinks,allcolors=linkblue]{hyperref}
\usepackage[capitalize]{cleveref}
\newcommand{\armstitle}{ARMS: Alarm-triggered Routing with Matched Supervision for Frozen Vision-Language-Action Policies}
\newcommand{\authorlist}{Jianyu Chen, Chenyang Jiang, Junyu Long, Guoying Sun, Yandong Guo, Yiren Zhao, Ziyang Rao, Yiling Wu, Hongyang Yu, Weiyu Guo, Jingyong Su}
\hypersetup{pdftitle={\armstitle},pdfauthor={\authorlist},pdfsubject={Main paper}}
\title{\armstitle}
\author{\authorlist}
\date{}
\newcommand{\aff}[1]{\textsuperscript{#1}}
\newcommand{\armsheading}{%
  \vbox to 131.798pt{\centering
  {\Large\bfseries ARMS: Alarm-triggered Routing with Matched Supervision for\\
  Frozen Vision-Language-Action Policies\par}
  \vskip 10pt
  {\fontsize{11.5}{14}\selectfont
  Jianyu Chen\aff{1,2}\quad Chenyang Jiang\aff{1,2}\quad Junyu Long\aff{1}\quad Guoying Sun\aff{1}\quad Yandong Guo\aff{3}\quad Yiren Zhao\aff{4}\par
  Ziyang Rao\aff{4}\quad Yiling Wu\aff{2}\quad Hongyang Yu\aff{2}\quad Weiyu Guo\aff{5}\quad Jingyong Su\aff{1}\par}
  \vskip 7pt
  {\fontsize{9.5}{11.3}\selectfont
  \aff{1}Harbin Institute of Technology, Shenzhen\qquad
  \aff{2}Peng Cheng Laboratory\qquad
  \aff{3}AI\textsuperscript{2} Robotics\par
  \aff{4}The Hong Kong University of Science and Technology (Guangzhou)\par
  \aff{5}The Hong Kong University of Science and Technology\par}
  \vfil}}
\makeatletter
\newcommand{\armssection}{\@startsection{section}{1}{\z@}{-10pt plus -2pt minus -2pt}{7pt}{\large\bfseries}}
\newcommand{\armssectionnumbered}[1]{\armssection{\texorpdfstring{\hskip -1em.~}{}#1}}
\renewcommand{\section}{\@ifstar{\armssection*}{\armssectionnumbered}}
\font\armsmedium=ptmb scaled 1100
\newcommand{\armssub}{\@startsection{subsection}{2}{\z@}{-8pt plus -2pt minus -2pt}{5pt}{\armsmedium}}
\newcommand{\armssubnumbered}[1]{\armssub{\texorpdfstring{\hskip -1em.~}{}#1}}
\renewcommand{\subsection}{\@ifstar{\armssub*}{\armssubnumbered}}
\newcommand{\armssubsub}{\@startsection{subsubsection}{3}{\z@}{-6pt plus -2pt minus -2pt}{3pt}{\normalfont\bfseries}}
\newcommand{\armssubsubnumbered}[1]{\armssubsub{\texorpdfstring{\hskip -1em.~}{}#1}}
\renewcommand{\subsubsection}{\@ifstar{\armssubsub*}{\armssubsubnumbered}}
\renewenvironment{abstract}{\centerline{\large\bfseries Abstract}\vspace*{12pt}\noindent\itshape\ignorespaces}{\vspace*{12pt}}

\renewcommand\paragraph{\@startsection{paragraph}{4}{\z@}{4pt plus 1pt minus 1pt}{-1em}{\normalfont\normalsize\bfseries}}
\makeatother
\newskip\origtextfloatsep \origtextfloatsep=\textfloatsep
\newskip\origdbltextfloatsep \origdbltextfloatsep=\dbltextfloatsep
\newskip\origfloatsep \origfloatsep=\floatsep
\newskip\origdblfloatsep \origdblfloatsep=\dblfloatsep
\begin{document}
\twocolumn[\armsheading]
\pdfbookmark[0]{Main Paper}{arms-main}

\begin{abstract}
Frozen vision-language-action (VLA) policies exhibit complementary strengths across stages of a manipulation rollout. However, a failure configuration can challenge both policies, leaving a simple handoff ineffective. Our key insight is to compare candidate policies at the post-recovery state that corrective intervention actually produces, where the next VLA must resume control. We present ARMS (Alarm-triggered Routing with Matched Supervision), which couples bounded VLM-based recovery with matched counterfactual supervision to route frozen VLA policies. SAFER-accel combines SAFE and accel into a joint failure alarm. During execution, SAFER-accel detects impending failures and triggers Specific-Memory-Augmented-GPT (SMAG) recovery, which grounds numerical end-effector corrections in hierarchically retrieved demonstrations under a fixed GPT chunk budget. To select the next VLA, we train a dual-head gain router on repeated retain and switch continuations forked from identical post-recovery states, comparing candidates under the same recovery realization. Across 2,500 rollouts on RoboCasa365 and 2,000 on LIBERO-Pro, ARMS achieves 52.44\% and 58.70\% pooled success, respectively. It outperforms the strongest standalone VLA by 6.84 and 4.95 percentage points, and the initial-owner baselines by 12.40 and 12.55 points, respectively. A dual-arm humanoid deployment using progress-based post-recovery routing achieves 71.67\% success across three real-world tasks, surpassing standalone $\pi_{0.5}$ and $\pi_0$ by 5.00 and 10.00 percentage points, respectively.
\end{abstract}

\begin{figure}[t]
\centering
\includegraphics[width=0.92\columnwidth]{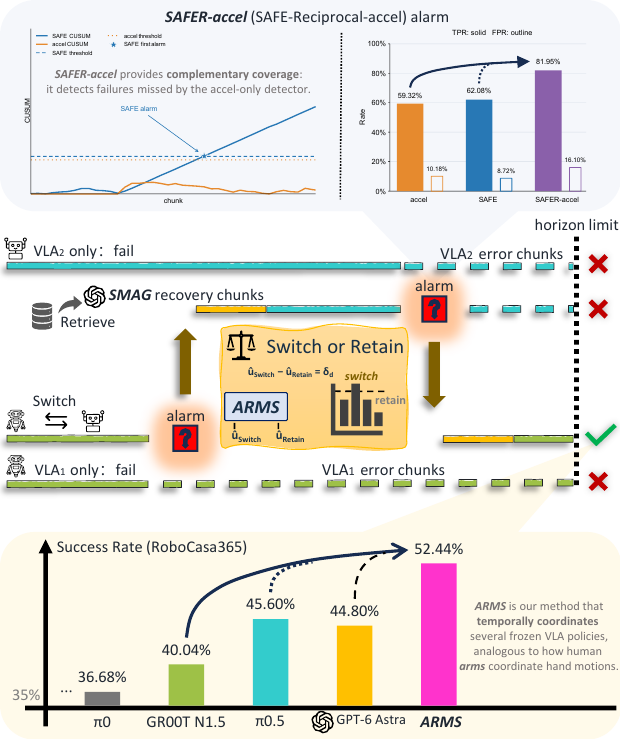}
\caption{\textbf{ARMS combines alarms, recovery, and routing.} Local VLA complementarity motivates routing after GPT correction. Top: equal-weight TPR and FPR means over three RoboCasa365 subsets and two policies (Section~\ref{sec:exp}); solid and outlined bars distinguish coverage and false alarms. The GPT-only bar uses a separate five-seed protocol; the VLA and ARMS bars use 50 seeds per task. RoboCasa365 success rates are 40.04\% for GR00T N1.5, 45.60\% for $\pi_{0.5}$, and 52.44\% for GR00T-start ARMS (Table~\ref{tab:main_results}).}
\label{fig:concept}
\end{figure}

\section{Introduction}
\label{sec:intro}

Generalist policies $\pi_0$, $\pi_{0.5}$, and GR00T N1.5 map vision and language to manipulation actions~\cite{pi0,pi05,gr00t15}. Their strengths vary across reaching, contact, and grasp correction within an episode. SWAP~\cite{swap} exploits this complementarity by learning routing values and selecting frozen policies at chunk boundaries. Such selection leaves a complementary question: how should the system repair a failure state before choosing the next policy?

SAFE~\cite{safe} detects execution risk, while numerical GPT control~\cite{gptastra} can apply corrective end-effector motions. Because recovery changes the workspace configuration, the relative competence of candidate VLAs can change with the intervention. We therefore supervise routing by comparing policy continuations from the state that recovery actually produces.

To construct this supervision offline, ARMS restores a saved state preceding an alarm, applies GPT correction, and branches into retain and switch continuations sharing the corrected state, execution history, and remaining time. Repeating recovery exposes diverse continuation states, while matched branching controls recovery variation within each policy comparison.

SAFER-accel initiates SMAG recovery with examples matched by task, initial scene, and local history (Figure~\ref{fig:concept}). RoboMeter assesses recovery and scores continuations to train the MLP router. An external intervention budget caps GPT usage; once exhausted, subsequent alarms route directly through the MLP. All action-producing models remain frozen during deployment.

Across 2,500 RoboCasa365~\cite{robocasa365} and 2,000 LIBERO-Pro~\cite{liberopro} rollouts, ARMS reaches 52.44\% and 58.70\% success. These exceed the respective strongest standalone VLAs by 6.84 and 4.95 points, and the initial VLAs by 12.40 and 12.55 points. On RoboCasa365, routing adds 9.72 points over fixed-GR00T SMAG recovery. Physical deployment with progress-based RoboMeter Switch reaches 71.67\% across three tasks. We contribute:
\begin{itemize}
\item An alarm-triggered framework coordinating frozen VLA policies through bounded memory-augmented GPT recovery and post-recovery routing.
\item A matched counterfactual curation pipeline with action-feature cluster rebalancing to supervise retain and switch gains from identical post-recovery states.
\item Evaluation on two simulation benchmarks and three humanoid tasks, showing consistent gains over standalone VLAs, fixed-owner recovery, and heuristic switching.
\end{itemize}

\section{Related Work}
\label{sec:related}

\paragraph{Policy composition within a rollout.}
SWAP~\cite{swap} uses Implicit Q-Learning~\cite{iql} critics for chunk-wise frozen-policy selection. VLA Handover~\cite{vlahandover} predicts on-robot VLA failure and hands off to a larger server model, studying success--communication trade-offs without retraining. ARMS supervises matched-horizon retain/switch continuations from shared post-correction states.

\paragraph{Failure recovery for learned policies.}
Recovery methods restore familiar states, learn corrections, or compose skills. Backtrack~\cite{backtrack} retraces recent motion; Rewind-IL~\cite{rewindil} revisits semantically verified checkpoints. Back to the Familiar Future~\cite{b2ff} selects pre-imagined visual milestones for foresight-conditioned VLAs. FailSafe~\cite{failsafe} generates failure--recovery action pairs to train a recovery VLM. Recova~\cite{recova} develops task and recovery policies in a digital twin and refines them with physical experience. RoboDuo~\cite{roboduo} delegates unfinished subtasks to an atomic-skill VLA; DiMuRe~\cite{dimure} selects program reuse, recovery skills, or corrective code. ARMS keeps both local policies frozen and learns owner-relative continuation gains from matched post-recovery branches.

\paragraph{Language models for robot intervention.}
GPT-6 Astra can produce numerical end-effector actions and cooperate with learned policies~\cite{gptastra}. A recent benchmark study~\cite{gptembodied} evaluates it across twelve embodied settings, including in-context learning and coordination with $\pi_{0.5}$, and documents failures in verification and recovery. Spotter~\cite{spotter} lets an embodied policy lead while a VLM monitors, corrects confirmed errors, and returns control. Auriga~\cite{auriga} uses geometric tools, trajectory previews, and tolerance checks; AHA~\cite{aha} provides language-based failure explanations. ARMS uses retrieved successful and failed experiences for bounded SMAG recovery, then learns whether to retain or replace the current local owner.

\paragraph{Risk monitoring and progress supervision.}
SAFE, accel, and VLA-Scope estimate execution risk~\cite{safe,accel,vlascope}; risk does not identify the best continuation policy. SayCan~\cite{saycan} grounds language choices in affordance values, while RoboMeter~\cite{robometer} learns robotic reward through trajectory comparisons. ARMS separates its SAFER-accel trigger, RoboMeter-based recovery assessment, and owner-relative gains, learning to distinguish beneficial switches from states favoring retention.

\section{ARMS}
\label{sec:method}

\begin{figure*}[t]
\centering
\includegraphics[width=\textwidth]{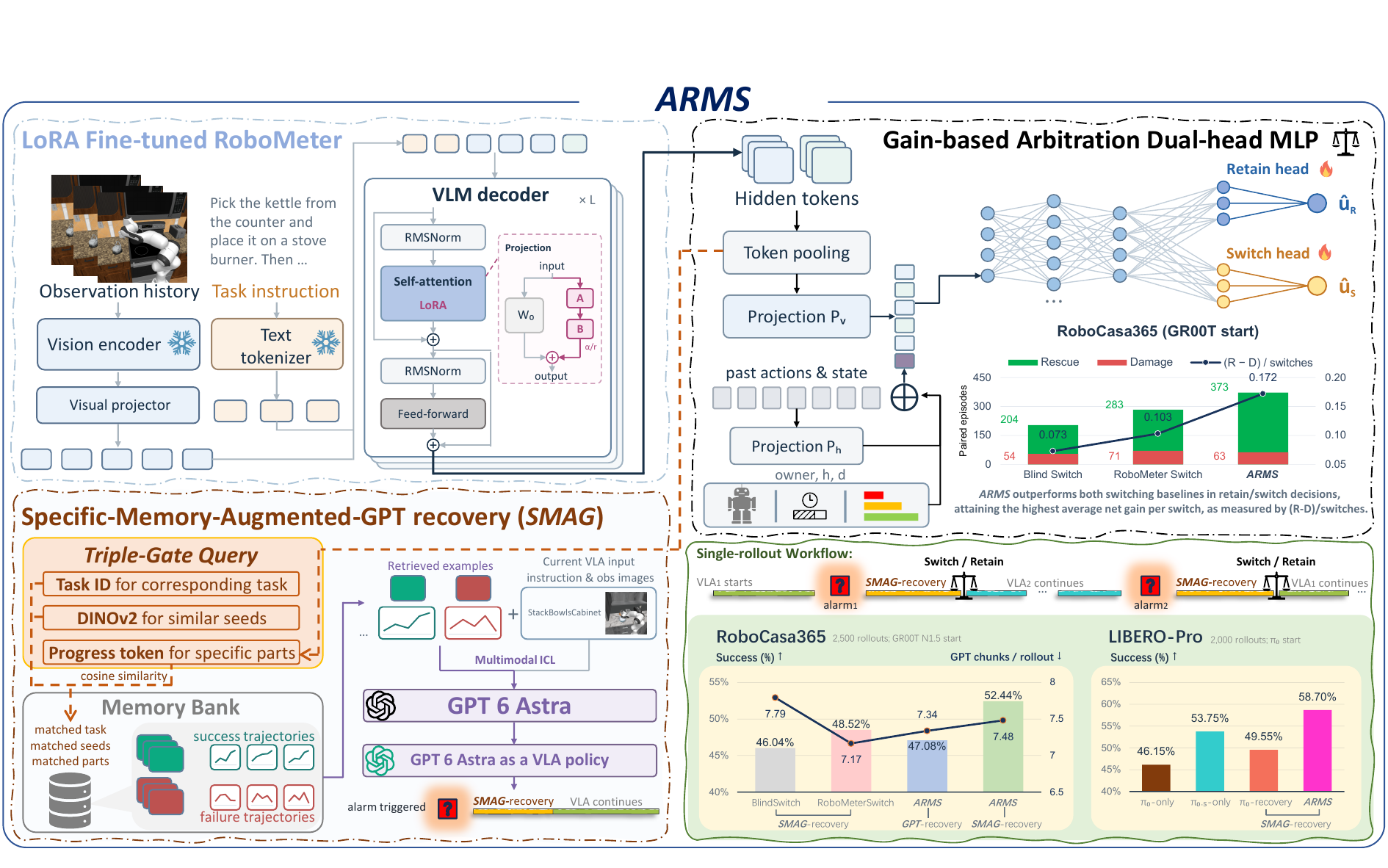}
\caption{\textbf{ARMS from observation to recovery and routing.} Left: adapted RoboMeter encodes visual and language history; SMAG retrieves task-, scene-, and history-matched examples for GPT correction. Upper right: pooled features, executed actions ($\mathcal H_t$), owner ($v_t$), remaining time ($h\equiv T_{\rm rem}$), and horizon ($d$) feed the dual-head gain MLP ($\hat u_R\equiv\hat u_{\rm ret}$, $\hat u_S\equiv\hat u_{\rm sw}$); the inset reports paired Rescue/Damage and $(R-D)$ per local VLA switch. Below: alarm-triggered handoffs and success/GPT-chunk comparisons. Primary starts are GR00T on RoboCasa365 and $\pi_0$ on LIBERO-Pro; an external budget bounds SMAG recovery.}

\label{fig:overview}
\end{figure*}

\begin{figure}[t]
\centering
\includegraphics[width=0.82\columnwidth]{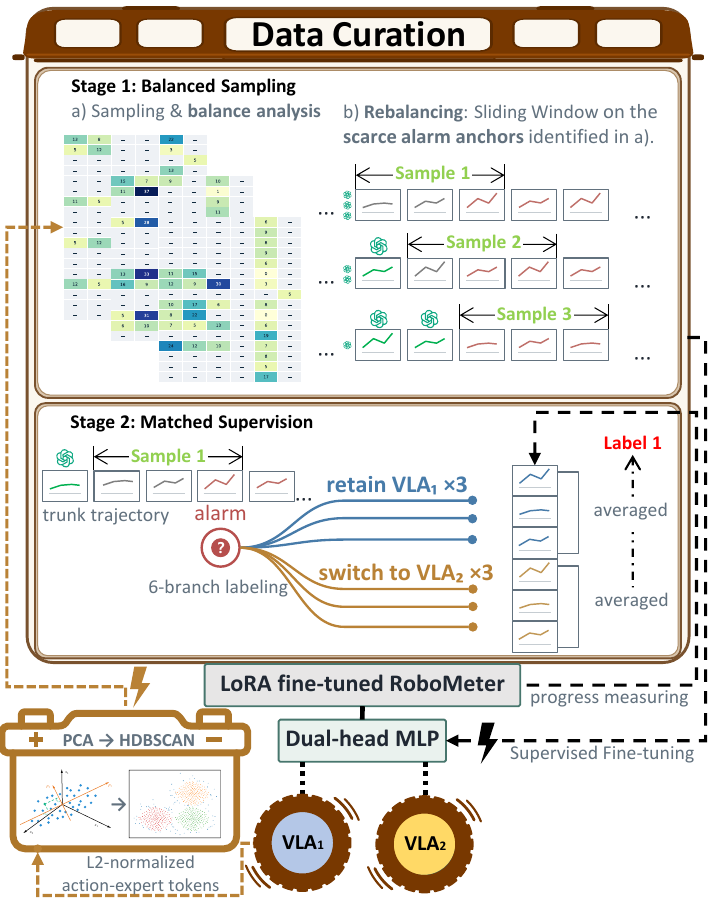}
\caption{\textbf{Data curation as a two-stage carriage.} The upper compartment balances alarm-state coverage; the lower compartment supplies matched retain and switch supervision. The battery represents VLA-feature analysis through PCA and HDBSCAN, powering targeted densification and thinning. RoboMeter scores the continuations to train the dual-head MLP, which routes the two VLA ``wheels'' toward task segments where their predicted progress is greater. The policies themselves remain frozen.}
\label{fig:sampling}
\end{figure}

ARMS detects risky execution, applies SMAG recovery, and selects the VLA to continue (Figure~\ref{fig:overview}). Simulation supports matched continuations from a shared corrected state for training the gain router (Figure~\ref{fig:sampling}). Physical deployment instantiates the same recovery-to-routing handoff with progress-based RoboMeter Switch (Section~\ref{sec:realworld}).

\subsection{Policies, Time Scales, and State}

ARMS coordinates two frozen VLA policies $\{\pi^{(1)},\pi^{(2)}\}$. The active policy is the \emph{owner}, indexed by $v_t\in\{1,2\}$. During temporary GPT control, this identity remains the reference for deciding whether to retain the preceding VLA or switch to the other one.

Let $c$ be the duration of one executed action chunk, $s=3c$ the minimum window, and $\mathcal T=\{s,2s,3s\}$ the prediction horizons. Benchmark-specific policies and time scales are given in Section~\ref{sec:exp}.

At decision time $t$, the router receives
\begin{equation}
x_t=(\ell,o_{\le t},\mathcal H_t,v_t,T_{\rm rem},d),
\label{eq:state}
\end{equation}
where $\ell$ is the instruction, $o_{\le t}$ the visual history, $\mathcal H_t$ the executed action and proprioceptive history, $v_t$ the owner, $T_{\rm rem}$ the remaining task time, and $d\in\mathcal T$ a prediction horizon.

\subsection{SAFER-accel}

\textbf{SAFE-Reciprocal-accel} (\textbf{SAFER-accel}) combines SAFE~\cite{safe} and accel~\cite{accel}. We train SAFE's risk predictor on development failures missed by accel and successful development trajectories that accel falsely alarms on. For detector $m\in\{\mathrm{SAFE},\mathrm{accel}\}$, score $\xi_{m,t}$ drives an independently calibrated CUSUM~\cite{cusum}:
\begin{equation}
\begin{aligned}
e_{m,t}&=\frac{\xi_{m,t}-\mu_m}{\max(\sigma_m,10^{-8})},\\
C_{m,t}&=\max(0,C_{m,t-1}+e_{m,t}-0.25).
\end{aligned}
\label{eq:cusum}
\end{equation}
Successful fitting trajectories determine $\mu_m,\sigma_m$; 50 successful calibration trajectories determine threshold $\eta_m$ using a fixed 90th-percentile order statistic. The direct OR triggers
\begin{equation}
A_t=\mathbb{1}\!\left[(C_{\mathrm{SAFE},t}>\eta_{\mathrm{SAFE}})
\lor(C_{\mathrm{accel},t}>\eta_{\mathrm{accel}})\right].
\label{eq:fusion}
\end{equation}
The union prioritizes failure recall while inheriting false positives from both streams, a trade-off evaluated in Section~\ref{sec:alarm_results}. Monitoring occurs at complete VLA chunk boundaries; changing owner resets or rebuilds its alarm state.

\subsection{Data Curation with Matched Branches}

\paragraph{Corrected starting states.}
Each policy supplies fixed-owner rollouts, or \emph{trunks}, with logged SAFER-accel triggers. Selected alarm points are \emph{anchors}, originally spaced $3s$ apart. For anchor $t$, GPT starts from a restored checkpoint at $t-W_{\rm rec}$ and applies numerical end-effector actions~\cite{gptastra}. Rewinding starts correction before the recorded alarm, allowing us to sample candidate post-recovery states from an earlier configuration. Original collection uses $W_{\rm rec}=3s$.

Original collection follows the endpoint-score rule in Section~\ref{sec:online}: correction ends after $2s$ or $3s$. Six continuations start at the actual endpoint, $t-s$ or $t$, with its remaining time. Offline and online GPT use the same causal input construction: current observations, execution history available at the current state, and SMAG examples retrieved for that state. Each stochastic correction run supplies a corrected state and executed history shared by its six continuations.

\paragraph{Six fixed-policy continuations.}
From each corrected state, three branches retain the owner and three use the other VLA. Each branch executes its fixed policy, and RoboMeter labels its progress gain at $d\in\mathcal T$. A $3s$ execution naturally supplies the observed $s$ and $2s$ prefix scores along the same rollout.

Terminal tails, checkpoint availability, and truncated branches are handled as detailed in the supplement.

\paragraph{Rebalancing sampling.}
Earlier failures can prevent rollouts from reaching later operations. Step indices poorly align these operations across rollouts, while RoboMeter provides relative progress within a rollout. Similar operations can also recur at distant stages. We therefore balance anchors by action-feature similarity: mean-pool the final-denoising action-head features for the executed chunk, L2-normalize, apply PCA~\cite{pca}, and run per-task HDBSCAN~\cite{hdbscan,hdbscan_software} to group anchors by operation-state similarity.

For each task and start, the median cluster occupancy defines the target; LIBERO-Pro pools the task's five perturbations. Below-median clusters add $s$-spaced anchors with one $s$-window of GPT correction. Above-median clusters use uniformly enlarged anchor spacing while retaining the $3s$ correction window. Section~\ref{sec:rebalancing_results} evaluates the resulting inventory and balance; the supplement specifies candidate eligibility and split assignment.

\subsection{SMAG: Triple-Gate Query for Recovery}

\emph{Specific-Memory-Augmented-GPT} (SMAG) supplies localized demonstrations. Constructing $[\tau-s,\tau+s]$ requires three coupled coordinates: the task pool, rollouts with comparable initial layouts, and timestamp $\tau$ matching the current execution history. Triple-Gate Query resolves these in order.

\paragraph{Gate 1: Task and embodiment.}
The bank contains pre-existing fixed-owner training trunks. We select the same benchmark and task with compatible embodiment, cameras, and actions, then separate successful and failed rollouts by their terminal outcomes.

\paragraph{Gate 2: Initial-scene matching.}
Normalized frozen DINOv2~\cite{dinov2} features compare initial external-camera images. We select up to three successful and three failed rollouts from distinct initial-state families within each outcome pool.

\paragraph{Gate 3: Local-history matching.}
Within each selected rollout $\rho$, we localize the history most similar to the query. For visual histories $\mathcal O_q$ and $\mathcal O_{\rho,i}$,
\begin{equation}
\begin{aligned}
k_q&=\operatorname{norm}(E_{\rm RM}(\ell,\mathcal O_q)),\\
i_\rho^*&=\arg\max_i k_q^\top\operatorname{norm}(E_{\rm RM}(\ell,\mathcal O_{\rho,i})).
\end{aligned}
\label{eq:retrieval}
\end{equation}
Here $E_{\rm RM}$ is the adapted, frozen RoboMeter encoder before the gain MLP, and $\operatorname{norm}(y)=y/\|y\|_2$. Histories span the preceding $s$ seconds. Index $i_\rho^*$ identifies the matching timestamp $\tau$ within rollout $\rho$.

Each case spans $[\tau-s,\tau+s]$ and includes synchronized three-view images at chunk starts, the anchor, and endpoints, plus every executed control-step action. Timestamps, action semantics, observed effects, and terminal outcome contextualize the case. One retrieved bundle serves the recovery event while fresh observations and execution feedback update each chunk. Payload construction and the prompt template are detailed in the supplement.

\subsection{Dual Gain Heads and Training}

We adapt RoboMeter~\cite{robometer} with LoRA~\cite{lora} using development progress and preference supervision, then freeze it to provide progress labels. Its encoder uses self-attention~\cite{transformer} and RMSNorm~\cite{rmsnorm}. A projection and shared MLP predict the two continuation gains:
\begin{equation}
\begin{aligned}
z_t&=f_\theta(E_{\rm RM}(\ell,o_{\le t}),\mathcal H_t,v_t,T_{\rm rem},d),\\
\hat u_{\rm ret}&=f_{\rm ret}(z_t),\qquad \hat u_{\rm sw}=f_{\rm sw}(z_t).
\end{aligned}
\label{eq:heads}
\end{equation}
Let $t_c$ be the actual corrected-state time, $P(t_c)$ its RoboMeter score, and $P_{a,k}(t_c+d)$ the score after repetition $k$ of choice $a\in\{\mathrm{ret},\mathrm{sw}\}$. The progress gain, three-branch target, and training loss are
\begin{equation}
\begin{aligned}
u_{a,k}^{(d)}&=P_{a,k}(t_c+d)-P(t_c),\\
\bar u_a^{(d)}&=\frac{1}{3}\sum_{k=1}^{3}u_{a,k}^{(d)},\\
\mathcal L&=\mathbb E_{\rm balanced}
\sum_{a\in\{\mathrm{ret},\mathrm{sw}\}}\operatorname{Huber}(\hat u_a-\bar u_a^{(d)}).
\end{aligned}
\label{eq:lgain}
\end{equation}
The router minimizes this Huber regression~\cite{huber} over the rebalanced data. Hierarchical sampling first selects tasks and initial-state families, then anchors, correction runs, and supported durations.

\subsection{Online Recovery and Routing}
\label{sec:online}

\paragraph{External GPT budget.}
The task budget $B$ is the mean successful GPT-only chunk count times $1/5$ on RoboCasa365 or $1/2$ on LIBERO-Pro, rounded upward. The controller accumulates executed GPT chunks $n$ over the rollout and permits another only while $n<B$. Reference grouping and fallback rules are detailed in the supplement.

\paragraph{Recovery and handoff.}
At an alarm, GPT begins SMAG recovery while budget remains. To limit intervention once progress improves, it first executes two $s$-windows with absolute RoboMeter endpoint scores $P_1,P_2$. With sufficient task time and budget, it hands off at $2s$ when $0<P_1<P_2$; otherwise it executes a third window, reaching $3s$. Budget exhaustion immediately routes a nonterminal state; later alarms go directly to routing. Native termination ends execution.

At handoff, the MLP compares gains at the longest supported horizon $d$ shared by both choices within $T_{\rm rem}$. The preceding VLA defines retain and switch. A validation-fixed threshold $\delta_d$ gives
\begin{equation}
\hat a=
\begin{cases}
\mathrm{sw},&\hat u_{\rm sw}-\hat u_{\rm ret}>\delta_d,\\
\mathrm{ret},&\text{otherwise}.
\end{cases}
\label{eq:decision}
\end{equation}
The selected owner executes one complete chunk before monitoring resumes. The supplement specifies horizon selection and boundary cases.

\section{Experiments}
\label{sec:exp}

\begin{table*}[t]
\centering
\caption{\textbf{Task success across benchmark-specific policy pairs.} ARMS routes between $\{\text{GR00T N1.5},\pi_{0.5}\}$ on RoboCasa365 and $\{\pi_0,\pi_{0.5}\}$ on LIBERO-Pro; standalone $\pi_0$ and GR00T N1.5 are included as additional references. RoboCasa365 uses 50 seeds/task; LIBERO-Pro has 400 episodes/perturbation, except the separate 10-seed/task/perturbation GR00T$^\dagger$ reference. Averages pool 2,500/2,000 episodes.}
\label{tab:main_results}
\small
\setlength{\tabcolsep}{3pt}
\resizebox{\textwidth}{!}{\begin{tabular}{lcccccccccc}
\toprule
 & \multicolumn{4}{c}{RoboCasa365} & \multicolumn{6}{c}{LIBERO-Pro perturbations} \\
\cmidrule(lr){2-5}\cmidrule(lr){6-11}
Method & \shortstack{Atomic\\Seen} & \shortstack{Comp.\\Seen} & \shortstack{Comp.\\Unseen} & Average & object & swap & lan & task & env & Average \\
\midrule
$\pi_0$-only & 52.00\% & 16.75\% & 39.38\% & 36.68\% & 75.00\% & 4.75\% & 86.00\% & 19.50\% & 45.50\% & 46.15\% \\
GR00T N1.5-only$^\dagger$ & 52.67\% & 23.00\% & 42.88\% & 40.04\% & 37.00\% & 1.00\% & 49.50\% & 4.25\% & 21.50\% & 22.65\% \\
$\pi_{0.5}$-only & 56.44\% & 19.88\% & 59.13\% & 45.60\% & 80.75\% & \textbf{25.75\%} & 88.75\% & 24.25\% & 49.25\% & 53.75\% \\
ARMS (Ours) & \textbf{62.56\%} & \textbf{29.13\%} & \textbf{64.38\%} & \textbf{52.44\%} & \textbf{90.00\%} & 22.50\% & \textbf{97.50\%} & \textbf{25.75\%} & \textbf{57.75\%} & \textbf{58.70\%} \\
\bottomrule
\end{tabular}}
\end{table*}

\subsection{Setup}

\paragraph{Benchmarks and models.}
RoboCasa365 has 18 Atomic Seen and 16 Composite Seen tasks in pretrain scenes, plus 16 Composite Unseen tasks in target scenes. LIBERO-Pro evaluates LIBERO~\cite{libero} tasks in 2,000 episodes, partitioned by five perturbations or four suites (Tables~\ref{tab:main_results} and~\ref{tab:routing}). RoboCasa365 GPT-only uses five seeds/task. Collection inventories and the rebalancing ablation are analyzed in Section~\ref{sec:rebalancing_results}.

RoboCasa365 routes GR00T N1.5 and $\pi_{0.5}$, starting from GR00T; LIBERO-Pro routes $\pi_0$ and $\pi_{0.5}$, starting from $\pi_0$. Alternative starts use $\pi_{0.5}$. At 20 Hz, RoboCasa365 executes 16-step chunks ($c=0.8$ s), giving horizons $\{2.4,4.8,7.2\}$ s. LIBERO-Pro executes five-step chunks ($c=0.25$ s), giving $\{0.75,1.5,2.25\}$ s.

\paragraph{Configurations and comparison.}
Simulation switching methods share SMAG recovery and the external cap. Blind switching changes owner; fixed-owner SMAG resumes its VLA. RoboCasa365 ablates GPT removal (w/o GPT) and base-prompt recovery (GPT-r); other ARMS variants use SMAG. Initial-owner comparisons retain the pair. LIBERO-Pro has six matched configurations plus GR00T. The primary start is the weaker standalone policy within each routing pair, a stress test of routing under limited initial competence. Alternative-start ablations assess sensitivity to this choice.

\paragraph{RoboMeter switch.}
From the post-recovery state at $t$, owner $v$ executes a probe window $d_{\rm RM}$. Frozen adapted RoboMeter gives $\Delta P_v(d_{\rm RM})=P(t+d_{\rm RM})-P(t)$ and
\begin{equation}
\hat a_{\rm RM}=\begin{cases}
\mathrm{sw},&\Delta P_v(d_{\rm RM})\le\theta_{\rm RM},\\
\mathrm{ret},&\text{otherwise}.
\end{cases}
\label{eq:rm_decision}
\end{equation}
Jointly scanning $d_{\rm RM}\in\{s,2s,3s\}$ and threshold $\theta_{\rm RM}$ on independent development rollouts selects the pair maximizing full-rollout success. Both are frozen for evaluation; the supplement specifies the calibration objective and budget-exhausted events.

\begin{table*}[t]
\centering
\caption{\textbf{Paired outcomes and intervention measurements.} Rescue/Damage (R/D) compare against GR00T-only on RoboCasa365 and $\pi_0$-only on LIBERO-Pro (500 episodes/suite). RoboCasa365-only intervention columns give local VLA owner changes and executed GPT chunks per rollout. All pairs use \emph{Shared Pre-Alarm Trunk / Snapshot Branching at First Alarm}; for $N$ pairs, $\Delta\mathrm{SR}=(R-D)/N$.}
\label{tab:routing}
\small
\setlength{\tabcolsep}{4pt}
\textbf{(a) RoboCasa365}\par\smallskip
\resizebox{\textwidth}{!}{\begin{tabular}{llccccc}
\toprule
Benchmark / split / scene & Method & SR & Rescue & Damage & VLA switches & GPT chunks/rollout \\
\midrule
RoboCasa / Atomic / pretrain & GR00T-only & 52.67\% (474) & \textit{n/a} & \textit{n/a} & \textit{n/a} & \textit{n/a} \\
RoboCasa / Atomic / pretrain & Alarm blind switch (SMAG-r) & 57.44\% (517) & 76 & 33 & 0.69 & 5.07 \\
RoboCasa / Atomic / pretrain & RoboMeter switch (SMAG-r) & 59.78\% (538) & 103 & 39 & 0.75 & 4.67 \\
RoboCasa / Atomic / pretrain & ARMS (GR00T start) & 62.56\% (563) & 122 & 33 & 0.49 & 3.78 \\
\midrule
RoboCasa / Comp. Seen / pretrain & GR00T-only & 23.00\% (184) & \textit{n/a} & \textit{n/a} & \textit{n/a} & \textit{n/a} \\
RoboCasa / Comp. Seen / pretrain & Alarm blind switch (SMAG-r) & 25.25\% (202) & 24 & 6 & 0.74 & 12.06 \\
RoboCasa / Comp. Seen / pretrain & RoboMeter switch (SMAG-r) & 25.75\% (206) & 37 & 15 & 0.87 & 9.94 \\
RoboCasa / Comp. Seen / pretrain & ARMS (GR00T start) & 29.13\% (233) & 56 & 7 & 0.65 & 11.74 \\
\midrule
RoboCasa / Comp. Unseen / target & GR00T-only & 42.88\% (343) & \textit{n/a} & \textit{n/a} & \textit{n/a} & \textit{n/a} \\
RoboCasa / Comp. Unseen / target & Alarm blind switch (SMAG-r) & 54.00\% (432) & 104 & 15 & 1.06 & 6.59 \\
RoboCasa / Comp. Unseen / target & RoboMeter switch (SMAG-r) & 58.63\% (469) & 143 & 17 & 0.86 & 7.20 \\
RoboCasa / Comp. Unseen / target & ARMS (GR00T start) & 64.38\% (515) & 195 & 23 & 1.05 & 7.38 \\
\bottomrule
\end{tabular}}

\par\smallskip
\textbf{(b) LIBERO-Pro task suites}\par\smallskip
\footnotesize
\begin{tabular*}{\textwidth}{@{\extracolsep{\fill}}lrrrrrrrr@{}}
\toprule
 & $\pi_0$-only & $\pi_{0.5}$-only & \multicolumn{3}{c}{$\pi_0$-only (SMAG-r)} & \multicolumn{3}{c}{ARMS ($\pi_0$ start)} \\
\cmidrule(lr){4-6}\cmidrule(lr){7-9}
Suite & SR & SR & SR & R & D & SR & R & D \\
\midrule
Spatial & 62.80\% (314) & 62.60\% (313) & 66.80\% (334) & 21 & 1 & \textbf{69.20\% (346)} & 60 & 28 \\
Object & 45.00\% (225) & 55.20\% (276) & 46.80\% (234) & 10 & 1 & \textbf{58.20\% (291)} & 76 & 10 \\
Goal & 39.80\% (199) & 50.40\% (252) & 43.80\% (219) & 62 & 42 & \textbf{55.60\% (278)} & 102 & 23 \\
Long & 37.00\% (185) & 46.80\% (234) & 40.80\% (204) & 51 & 32 & \textbf{51.80\% (259)} & 90 & 16 \\
\midrule
Overall & 46.15\% (923) & 53.75\% (1075) & 49.55\% (991) & 144 & 76 & \textbf{58.70\% (1174)} & 328 & 77 \\
\bottomrule
\end{tabular*}
\end{table*}

\paragraph{Metrics.}
Rescue counts resolved baseline failures; Damage counts newly introduced failures: successes = baseline successes + Rescue $-$ Damage for the full system. RoboCasa365 averages 16-step GPT chunks over all rollouts; LIBERO-Pro averages 5-step chunks over successful rollouts only. A local switch changes the VLA owner; a GPT chunk is one executed action sequence.

\subsection{Task Success and Paired Outcomes}

\paragraph{RoboCasa365.}

GR00T-start ARMS reaches 52.44\% pooled success, exceeding $\pi_{0.5}$ by 6.84 points and GR00T by 12.40 (Table~\ref{tab:main_results}). Shared-recovery gains are 6.40/3.92 points over blind/RoboMeter switching. Composite Unseen reaches 64.38\%, versus 42.88\%/59.13\% for GR00T/$\pi_{0.5}$.

\begin{figure*}[t]
\centering
\includegraphics[width=0.90\textwidth]{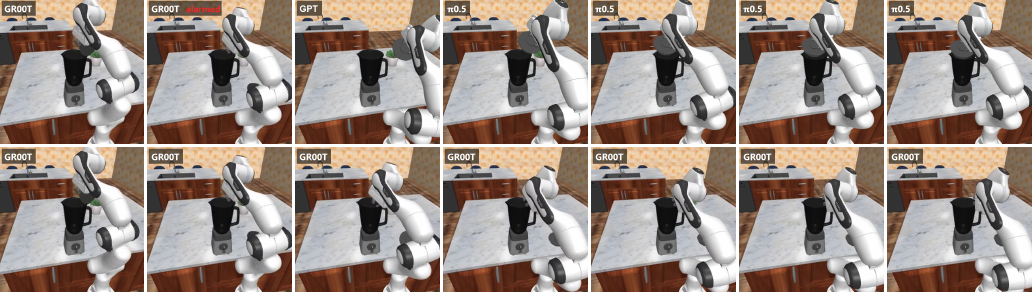}
\caption{\textbf{From an out-of-view failure to recovery and rerouting in a blender-lid sequence.} After the alarm, the lid remains visible to the global camera while leaving the wrist-camera field of view, placing the VLA in a confused state. SMAG recovery applies corrective end-effector motions to bring the lid back into view, after which ARMS hands control to the selected VLA to continue the task. The upper row traces this GR00T-to-GPT-to-$\pi_{0.5}$ sequence; the lower row shows the GR00T-only trajectory. Corner labels identify the active controller.}
\label{fig:case}
\par\vspace{5pt}
\includegraphics[width=\textwidth]{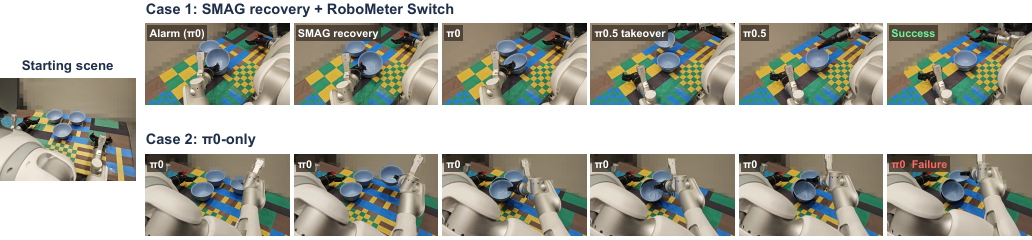}
\caption{\textbf{SMAG recovery precedes successful physical bowl stacking.} Left: starting scene. Upper row (Case 1): $\pi_0$ has displaced the bottom bowl when the alarm fires. SMAG recovery attempts to push it back toward a configuration resembling VLA training scenes. After $\pi_0$ executes a progress-assessment window, RoboMeter Switch selects $\pi_{0.5}$, which makes a smaller residual deviation and completes stacking. Lower row (Case 2): without recovery and routing, $\pi_0$ makes larger deviations and fails.}
\label{fig:realworld_case}
\end{figure*}

Against GR00T-only, 373 Rescue and 63 Damage cases across 2,500 episodes give exact two-sided, episode-level McNemar~\cite{mcnemar} $p=1.19\times10^{-54}$. Split counts are 122/33, 56/7, and 195/23, with $p=3.33\times10^{-13}, 1.36\times10^{-10}, 3.80\times10^{-35}$, respectively. Figure~\ref{fig:case} illustrates one recovery-to-routing sequence.

\paragraph{LIBERO-Pro.}
$\pi_0$-start ARMS reaches 58.70\%, gaining 4.95/12.55 points over $\pi_{0.5}$/$\pi_0$ (Table~\ref{tab:main_results}). It leads both VLAs in every suite and $\pi_{0.5}$ in four perturbations, trailing on swap by 3.25 points. Fixed-owner SMAG reaches 49.55\%/57.65\% for $\pi_0$/$\pi_{0.5}$; ARMS adds 183/21 successes (Table~\ref{tab:start_libero}).

Against matched $\pi_0$-only rollouts, 328 Rescue and 77 Damage cases yield 251 additional successes (exact two-sided, episode-level McNemar $p=5.69\times10^{-38}$).

\paragraph{LIBERO-Pro GPT reference.}
GPT-only reaches 95.33\% (572/600; three seeds/task/perturbation). Successful rollouts average 21.76/30.18/24.59/53.95 chunks on Spatial/Object/Goal/Long.

\subsection{Routing Behavior and GPT Chunks}

Across RoboCasa365 splits, Rescue $-$ Damage is +89/+49/+172 for ARMS, versus +43/+18/+89 for blind and +64/+22/+126 for RoboMeter switching (Table~\ref{tab:routing}). ARMS records more Rescue cases than blind switching in every split; Damage is equal on Atomic Seen and higher on both Composite splits. ARMS averages 7.48 GPT chunks/rollout, between blind switching (7.79) and RoboMeter switching (7.17); splitwise costs vary (Table~\ref{tab:routing}). Successful LIBERO-Pro rollouts use 6.37/5.98 chunks with $\pi_0$/$\pi_{0.5}$-start ARMS, versus 7.53/5.11 with fixed-owner SMAG. Weighted mean GPT response times are 24.44 s/chunk on RoboCasa365 and 16.18 s/chunk on LIBERO-Pro.

\subsection{Component and Initial-Owner Ablations}

\begin{table}[t]
\centering
\caption{\textbf{RoboCasa365 component and initial-owner comparisons.} ARMS uses gain-only training; SMAG recovery is the default. VLA systems/GPT-only use 50/5 seeds per task.}
\label{tab:components}
\footnotesize
\setlength{\tabcolsep}{3pt}
\resizebox{\columnwidth}{!}{\begin{tabular}{lcccc}
\toprule
Configuration & Atomic & \shortstack{Comp.\\Seen} & \shortstack{Comp.\\Unseen} & Average \\
\midrule
GR00T-only & 52.67\% & 23.00\% & 42.88\% & 40.04\% \\
GR00T-only (SMAG-r) & 55.89\% & 25.13\% & 45.50\% & 42.72\% \\
\midrule
$\pi_{0.5}$-only & 56.44\% & 19.88\% & 59.13\% & 45.60\% \\
$\pi_{0.5}$-only (SMAG-r) & 59.33\% & 22.38\% & 62.25\% & 48.44\% \\
\midrule
ARMS (GR00T start, w/o GPT) & 54.44\% & 23.88\% & 45.38\% & 41.76\% \\
ARMS (GR00T start, GPT-r) & 60.89\% & 26.75\% & 51.88\% & 47.08\% \\
ARMS (GR00T start, w/o Rebalance) & 61.33\% & 27.88\% & 61.50\% & 50.68\% \\
Alarm blind switch (SMAG-r) & 57.44\% & 25.25\% & 54.00\% & 46.04\% \\
RoboMeter switch (SMAG-r) & 59.78\% & 25.75\% & 58.63\% & 48.52\% \\
ARMS (GR00T start) & 62.56\% & \textbf{29.13\%} & 64.38\% & 52.44\% \\
\midrule
ARMS ($\pi_{0.5}$ start) & \textbf{64.89\%} & 27.88\% & \textbf{67.38\%} & \textbf{53.84\%} \\
\midrule
GPT-only (5 seeds/task) & 57.78\% & 28.75\% & 46.25\% & 44.80\% \\
\bottomrule
\end{tabular}}
\end{table}

\paragraph{Routing beyond fixed-owner recovery.}
SMAG raises fixed GR00T success to 42.72\% (+67 successes). ARMS adds 243 successes or 9.72 points and exceeds $\pi_{0.5}$-only (SMAG-r) by 100 successes or 4.00 points (Table~\ref{tab:components}), supporting VLA selection after recovery. Rebalancing improves every split: +1.76 points pooled and +2.88 on Composite Unseen (Section~\ref{sec:rebalancing_results}).

\paragraph{Recovery and retrieved context.}
Removing GPT reduces ARMS to 41.76\% ($-$267 successes; $-$10.68 points). Base-prompt recovery reaches 47.08\%, adding 133 successes; SMAG adds 134 more or 5.36 points. SMAG changes GPT chunks from 4.36/11.56/6.46 to 3.78/11.74/7.38, reducing Atomic usage but increasing Composite usage.

\begin{table}[t]
\centering
\caption{\textbf{LIBERO-Pro variants and GPT reference.} VLA/GPT-only: 400/120 episodes per perturbation, 2,000/600 pooled. Bold compares VLA-based variants.}
\label{tab:start_libero}
\scriptsize
\setlength{\tabcolsep}{2pt}
\resizebox{\columnwidth}{!}{\begin{tabular}{lrrrrrr}
\toprule
Configuration & object & swap & lan & task & env & Average \\
\midrule
$\pi_0$-only & 75.00\% & 4.75\% & 86.00\% & 19.50\% & 45.50\% & 46.15\% \\
$\pi_0$-only (SMAG-r) & 80.50\% & 5.75\% & 91.25\% & 21.75\% & 48.50\% & 49.55\% \\
$\pi_{0.5}$-only & 80.75\% & 25.75\% & 88.75\% & 24.25\% & 49.25\% & 53.75\% \\
$\pi_{0.5}$-only (SMAG-r) & 86.00\% & \textbf{28.25\%} & 94.75\% & 26.75\% & 52.50\% & 57.65\% \\
ARMS ($\pi_0$ start) & 90.00\% & 22.50\% & 97.50\% & 25.75\% & 57.75\% & 58.70\% \\
ARMS ($\pi_{0.5}$ start) & \textbf{93.25\%} & 26.75\% & \textbf{98.75\%} & \textbf{28.75\%} & \textbf{61.75\%} & \textbf{61.85\%} \\
\midrule
GPT-only & 92.50\% & 95.83\% & 97.50\% & 95.83\% & 95.00\% & 95.33\% \\
\bottomrule
\end{tabular}}
\end{table}

\paragraph{Initial-owner sensitivity.}
Starting from the stronger standalone $\pi_{0.5}$ further raises RoboCasa365/LIBERO-Pro success to 53.84\%/61.85\% (+1.40/+3.15 points; Tables~\ref{tab:components} and~\ref{tab:start_libero}). RoboCasa365 loses 1.25 points on Composite Seen but improves elsewhere. LIBERO-Pro improves in every perturbation and suite; on swap, 26.75\% now exceeds standalone $\pi_{0.5}$'s 25.75\%. Thus routing benefits both weaker and stronger initial owners in pooled success.

Against $\pi_{0.5}$-only, alternative-start Rescue/Damage are 320/114 on RoboCasa365 and 186/24 on LIBERO-Pro, with exact McNemar $p=1.04\times10^{-23}/3.10\times10^{-32}$. The supplement gives split counts.

\subsection{SAFER-accel Diagnostics}
\label{sec:alarm_results}

RoboCasa365 alarm evaluation uses 20 seeds per Atomic task and 10 per Composite task (Table~\ref{tab:alarm}). Figure~\ref{fig:concept} averages the six subset--policy means equally: accel, SAFE, and SAFER-accel have TPRs 59.32\%, 62.08\%, and 81.95\%, with FPRs 10.18\%, 8.72\%, and 16.10\%. This macro average highlights the substantial recall gain (+19.87 points in TPR) alongside the false-alarm trade-off; full constituent results are in the supplement.

\begin{table}[t]
\centering
\caption{\textbf{SAFER-accel diagnostics.} RoboCasa365: 1,360 fixed-test trajectories, five-repeat mean $\pm$ std. LIBERO-Pro: 2,000 frozen-threshold replays/policy. Lead is median alarm-to-termination time among detected failures.}
\label{tab:alarm}
\footnotesize
\setlength{\tabcolsep}{3pt}
\resizebox{\columnwidth}{!}{\begin{tabular}{llccc}
\toprule
Subset & Actor & TPR (\%) & FPR (\%) & Lead (s) \\
\midrule
\multicolumn{5}{l}{\textit{RoboCasa365}} \\
Atomic & $\pi_{0.5}$ & 89.94$\pm$6.15 & 12.83$\pm$5.68 & 15.49$\pm$2.54 \\
Atomic & GR00T & 89.03$\pm$7.97 & 22.78$\pm$6.33 & 17.81$\pm$0.93 \\
Comp. Seen & $\pi_{0.5}$ & 86.02$\pm$4.93 & 18.92$\pm$2.70 & 76.04$\pm$2.25 \\
Comp. Seen & GR00T & 76.67$\pm$3.33 & 16.00$\pm$2.85 & 62.46$\pm$1.36 \\
Comp. Unseen & $\pi_{0.5}$ & 80.29$\pm$5.36 & 9.57$\pm$1.42 & 61.31$\pm$4.93 \\
Comp. Unseen & GR00T & 69.77$\pm$7.89 & 16.49$\pm$3.50 & 61.34$\pm$3.88 \\
\midrule
\multicolumn{5}{l}{\textit{LIBERO-Pro}} \\
All & $\pi_0$ & 93.59 & 25.57 & 8.50 \\
All & $\pi_{0.5}$ & 95.46 & 29.67 & 8.75 \\
\bottomrule
\end{tabular}}
\end{table}

In Table~\ref{tab:alarm}, Lead measures the median time from the first alarm to native episode termination among detected failures, while fusion trades a higher joint FPR for improved recall.

\paragraph{LIBERO-Pro failure detection.}
LIBERO-Pro diagnostics recompute features with frozen thresholds while replaying saved actions. The supplement gives suite and pooled results.

\subsection{Real-World Deployment}
\label{sec:realworld}

\paragraph{Robot and training.}
A dual-arm humanoid receives head/two-wrist images, language, and eight recent joint/gripper states. Each VLA is jointly fine-tuned on three tasks for 30,000 steps (approximately 20 epochs), then frozen with one checkpoint per policy.

\paragraph{Data and controller.}
SMAG memory and RoboMeter fit/calibration use 600 trajectories: 100 successes and 100 failures per task, excluding evaluation seeds. RoboMeter uses a 160/40 split per task. The supplement lists the 164,683 frames by task.

On hardware, ARMS starts from $\pi_0$, uses SAFER-accel-triggered SMAG recovery, then applies RoboMeter Switch (Eq.~\ref{eq:rm_decision}) to the current owner's progress to select the next VLA. This progress-based arbitration enables reset-free physical deployment without requiring counterfactual state branching.

\begin{table}[t]
\centering
\caption{\textbf{Real-world SR in percent (successes).} Our physical ARMS variant starts from $\pi_0$ and couples SMAG recovery with RoboMeter Switch. Each method uses 20 seeds/task, 60 trials total.}
\label{tab:realworld}
\footnotesize
\setlength{\tabcolsep}{3pt}
\begin{tabular*}{\columnwidth}{@{\extracolsep{\fill}}lrrr@{}}
\toprule
Task & $\pi_0$-only & $\pi_{0.5}$-only & \shortstack{ARMS (Physical)\\RoboMeter Switch\\($\pi_0$ start)} \\
\midrule
Barcode scanning & 50 (10) & \textbf{60 (12)} & \textbf{60 (12)} \\
Handover \& placement & 55 (11) & 55 (11) & \textbf{60 (12)} \\
Bowl stacking & 80 (16) & 85 (17) & \textbf{95 (19)} \\
\midrule
Overall & 61.67 (37) & 66.67 (40) & \textbf{71.67 (43)} \\
\bottomrule
\end{tabular*}
\end{table}

\paragraph{Results.}
Physical ARMS reaches 71.67\%, gaining 10/5 points over standalone $\pi_0$/$\pi_{0.5}$ (Table~\ref{tab:realworld}), matching $\pi_{0.5}$ on scanning and improving handover/stacking. Figure~\ref{fig:realworld_case} contrasts its recovery and routing with a $\pi_0$-only failure.

\subsection{Rebalancing Size and Task Success}
\label{sec:rebalancing_results}

\begin{table}[t]
\centering
\caption{\textbf{Rebalancing improves occupancy balance and success.} Anchor mass across all data-split roles ($N_0\!\to\!N_b$), reduction ($\downarrow N$), and task-macro Gini. Bottom: GR00T-start RoboCasa365 SR, 2,500 episodes.}
\label{tab:rebalancing}
\footnotesize
\setlength{\tabcolsep}{2.5pt}
\begin{tabular*}{\columnwidth}{@{\extracolsep{\fill}}lrrr@{}}
\toprule
Start & $N_0\!\to\!N_b$ & $\downarrow N$ (\%) & Gini $\downarrow$ \\
\midrule
\multicolumn{4}{l}{\textit{RoboCasa365}} \\
GR00T & $1{,}924\!\to\!1{,}659$ & 13.77 & $.2935\!\to\!.0397$ \\
$\pi_{0.5}$ & $8{,}332\!\to\!6{,}758.5$ & 18.89 & $.2158\!\to\!.1064$ \\
\midrule
\multicolumn{4}{l}{\textit{LIBERO-Pro}} \\
$\pi_0$ & $4{,}113\!\to\!3{,}996$ & 2.84 & $.1901\!\to\!.0095$ \\
$\pi_{0.5}$ & $3{,}887\!\to\!3{,}720.5$ & 4.28 & $.1757\!\to\!.0287$ \\
\midrule
\multicolumn{4}{l}{\textit{RoboCasa365 success: GR00T-start ARMS}} \\
\multicolumn{2}{l}{w/o Rebalance: 50.68\%} & \multicolumn{2}{r}{Full: \textbf{52.44\%}} \\
\bottomrule
\end{tabular*}
\end{table}

Rebalancing lowers pooled anchor mass by 17.93\%/3.54\% on RoboCasa365/LIBERO-Pro and reduces occupancy inequality (Table~\ref{tab:rebalancing}). On RoboCasa365, it raises GR00T-start success from 50.68\% to 52.44\%, adding 44 successes (1.76 points). The supplement details residual median gaps, occupancy metrics, rounding, and heatmaps.

\subsection{Limitations}

\paragraph{Policy competence asymmetry.}
On LIBERO-Pro swap, $\pi_0$ achieves 4.75\% versus $\pi_{0.5}$'s 25.75\%; $\pi_0$-start ARMS reaches 22.50\%, trailing by 3.25 points. Routing errors or retaining the weaker owner can undermine gains under such asymmetry. Task-level competence priors could exclude severely degraded candidates.

\paragraph{False alarms and intervention latency.}
SAFER-accel inherits false positives from both constituent monitors: FPRs are 9.57--22.78\% on RoboCasa365 and 25.57--29.67\% on LIBERO-Pro (Table~\ref{tab:alarm}). False alarms can consume GPT allowance, add retrieval and VLM inference delays, and trigger unnecessary handoffs on successful trajectories.

\paragraph{Missed interventions on silent failures.}
Detector recall limits failure-intervention coverage: roughly 5--30\% of native failures remain undetected in Table~\ref{tab:alarm}. Trajectories that never trigger SAFER-accel receive neither SMAG recovery nor policy arbitration.

\section{Conclusion}
\label{sec:conclusion}

We introduced \textbf{ARMS}, an alarm-triggered framework that coordinates frozen VLA policies by coupling memory-augmented GPT recovery (SMAG) with post-recovery routing. By supervising retain/switch gains from matched post-recovery states in simulation and employing progress-based arbitration for reset-free physical deployment, ARMS substantially outperforms standalone VLAs and switching baselines across 4,500 simulation rollouts on RoboCasa365 and LIBERO-Pro as well as real-world humanoid manipulation tasks.

\clearpage
\section*{LLM Usage Statement}
OpenAI Codex assisted with language polishing, bibliography verification, LaTeX formatting, and figure export. GPT-6 Astra provides the recovery controller described in Section~\ref{sec:method}. The authors specified the method and protocols, supplied experimental measurements, and verified the claims, references, and final artifacts.

{
    \small
    \setlength{\bibsep}{0pt plus 0pt}
        
}
\end{document}